\documentclass[10pt,twocolumn,letterpaper]{article}

\usepackage[pagenumbers]{iccv} 

\usepackage{graphicx}
\usepackage{amsmath}
\usepackage{amssymb}
\usepackage{booktabs}
\usepackage{array}
\newcolumntype{L}[1]{>{\raggedright\arraybackslash}p{#1}}
\usepackage{multirow}
\usepackage{xspace}
\usepackage[dvipsnames]{xcolor}

\definecolor{iccvblue}{rgb}{0.21,0.49,0.74}
\usepackage[pagebackref,breaklinks,colorlinks,allcolors=iccvblue]{hyperref}
\usepackage[capitalize]{cleveref}
\crefname{section}{Sec.}{Secs.}
\Crefname{section}{Section}{Sections}
\crefname{table}{Tab.}{Tabs.}
\Crefname{table}{Table}{Tables}

\def\confName{ICCV}
\def\confYear{2027}

\newcommand{\ours}{Scene-SSM\xspace}
\newcommand{\dist}[1]{$\geq$#1\,m}

\title{Scene-SSM: A World-Anchored State Space Memory for Streaming LiDAR Semantic Segmentation}

\author{
Sheng-Wei Chan\quad Hsin-Jui Pan\quad Chun-Po Shen\quad Chia-Min Lin\quad Yung-Che Wang\quad Jen-Shiun Chiang\textsuperscript{*}\\
Department of Electrical and Computer Engineering, Tamkang University\\
{\tt\small \{412440330, 412440314, 412441064, 170587, 614450012\}@o365.tku.edu.tw}\\
{\tt\small chiang@mail.tku.edu.tw}
}

\begin{document}
\twocolumn[{%
\renewcommand\twocolumn[1][]{#1}%
\maketitle
\begin{center}
\captionsetup{type=figure}
\includegraphics[width=\textwidth]{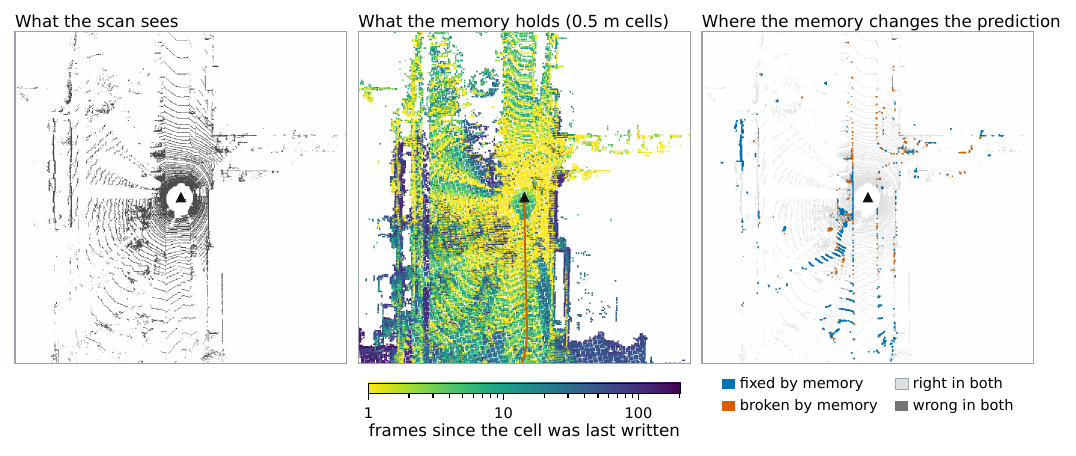}
\captionof{figure}{\textbf{A single scan and the memory of \ours.} Left: one scan of SemanticKITTI sequence 08 (frame 1904) within 50\,m, seen from above, with the car at the center (triangle) driving upward. Middle: the 0.5\,m cells that \ours keeps in world coordinates, colored by the number of frames since each cell was last written; the orange line is the path of the car. Right: the points whose label changes when the memory is enabled, compared with the frozen backbone: blue points are corrected and orange points become wrong. Nearly a third of the corrected points (929 of 2{,}974) lie beyond 40\,m, where the scan has only 3\% of its points.}
\label{fig:teaser}
\end{center}%
\vspace{0.6em}
}]
{\let\thefootnote\relax\footnotetext{\textsuperscript{*}Corresponding author.}}

\begin{abstract}
LiDAR semantic segmentation networks usually label each scan independently, even though a vehicle observes the same scene many times as it drives.
This independence is most harmful in distant and occluded regions, where a single scan contains only a few points.
We present \ours, a lightweight memory that turns a frozen single-scan segmentation network into a streaming one.
\ours maintains a sparse grid of state tokens anchored in world coordinates at five resolutions.
For each incoming scan, every point first retrieves information from the stored cells around it through local attention, and the retrieved feature is added to the backbone feature through a zero-initialized residual.
Only then is the scan written into the memory, where each cell updates its state with a gated linear recurrence.
Because reading precedes writing and the residual starts at zero, the network with an empty memory is exactly the original backbone, so every improvement can be attributed to the memory.
With only 0.21\,M trainable parameters and 6.9\,ms of additional latency per frame, \ours improves a frozen PTv3 from 67.35 to 70.83 mIoU on SemanticKITTI validation under a strict streaming protocol, and by 12.47 mIoU beyond 40\,m.
A controlled study of 14 design variants further shows that the gain comes mainly from accumulating evidence at the same locations over time, and that an update gate aware of the stored state is the key ingredient.
\end{abstract}

\section{Introduction}
\label{sec:intro}

LiDAR semantic segmentation assigns a semantic label to every point of a LiDAR scan and is a core component of autonomous driving systems.
Modern networks, from range-image and sparse-convolution models to point transformers~\cite{rangenet,kpconv,minkowski,spvnas,cylinder3d,waffleiron,ptv3}, have steadily improved single-scan accuracy.
In deployment, however, scans arrive as a continuous stream at about 10\,Hz, and consecutive scans observe largely the same scene. Processing each scan independently discards this redundancy. The cost of this independence is highest where single-scan evidence is weakest.
Point density decreases rapidly with range, so distant objects and thin structures such as poles and traffic signs receive only a handful of points, and occluded regions receive none.
On SemanticKITTI, our single-scan backbone reaches 69.4 mIoU within 10\,m but only 38.5 mIoU beyond 40\,m (\cref{tab:distance}).
Many of these regions, however, were observed a few frames earlier from a shorter distance.
A model that remembers what it has seen should be able to recover them (\cref{fig:teaser}).

Existing temporal approaches follow two directions.
Multi-scan methods aggregate a fixed window of past scans or features~\cite{svqnet,taseg,mars3d,fourdcs}, so their cost grows with the window and their temporal horizon is bounded by it.
Memory-based methods instead maintain a recurrent state, such as a range-image memory aligned with the ego motion~\cite{duerr2020} or a sparse latent memory in world coordinates refined by a sparse convolutional GRU~\cite{memoryseg}.
These memories are usually trained together with a modified segmentation network; MemorySeg, for instance, retrains its decoder~\cite{memoryseg}.
The single-scan model therefore changes together with the memory, which complicates both deployment as an add-on and the attribution of the gains. In this paper, we ask how much a memory alone can contribute when the segmentation network is left untouched.
We propose \ours, a memory layer inserted between a frozen backbone and its frozen classifier (\cref{fig:overview}).
\ours stores one state token per world cell at five resolutions, from 0.25 to 4\,m.
Since cells are indexed in world coordinates, the same location maps to the same token in every frame, without re-voxelization or cross-frame matching.
Each incoming scan first reads the memory: every point attends to the stored cells in its neighborhood, and the resolutions are combined by stick-breaking from fine to coarse.
The retrieved feature is added to the backbone feature through a zero-initialized residual.
Only afterwards is the scan written into the memory, where each cell updates its state with a gated linear recurrence, \ie, a selective state-space model~\cite{mamba} that runs independently in every world cell.
This design has two useful properties.
First, an empty memory reproduces the backbone exactly, so single-scan accuracy is preserved and every improvement is attributable to the memory.
Second, the cost per frame depends on the size of the scan and of the local neighborhood, not on the length of the sequence.

On SemanticKITTI~\cite{semantickitti} validation, under a strict streaming protocol in which every raw point is scored after a single forward pass without test-time augmentation, \ours improves a frozen PTv3~\cite{ptv3} from 67.35 to 70.83 mIoU.
The improvement grows with distance and reaches +12.47 mIoU beyond 40\,m, and 18 of the 19 classes improve.
These gains require only 0.21\,M trainable parameters and add 6.9\,ms to the 84.1\,ms of the backbone on an RTX 4090. Beyond the final model, we study what such a memory actually needs.
We trained 14 design variants and fixed the comparison and the decision threshold of each test before running it.
The results challenge two intuitive principles that motivated our initial design: neither an evidence-dependent resolution nor scale-dependent forgetting rates are necessary, and a single 0.5\,m level performs on par with five levels.
Instead, the gain comes mainly from accumulating evidence at the same locations over time, and the most important ingredient is an update gate that compares the new observation with the stored state. Our contributions are summarized as follows:
\begin{itemize}
\item We propose \ours, a plug-in streaming memory for frozen LiDAR segmentation networks. It reproduces the backbone exactly when the memory is empty, and its per-frame cost is independent of the sequence length.
\item Under a strict streaming protocol on SemanticKITTI, \ours improves a frozen PTv3 by 3.48 mIoU overall and by 12.47 mIoU beyond 40\,m, with 0.21\,M trainable parameters and 6.9\,ms of additional latency.
\item We present a controlled study with pre-specified criteria that identifies which components of a world-coordinate memory matter, including negative results that can simplify future designs.
\end{itemize}

\section{Related Work}
\label{sec:related}

\paragraph{LiDAR semantic segmentation}
Single-scan LiDAR segmentation has been approached with range-image networks~\cite{rangenet}, point convolutions~\cite{kpconv}, sparse voxel convolutions~\cite{minkowski,spvnas,cylinder3d}, projection-based backbones~\cite{waffleiron} and, more recently, point transformers~\cite{ptv3}.
These networks process each scan independently.
Our work is complementary: we keep such a network frozen and add a memory on top of its features.
We use PTv3~\cite{ptv3} as the backbone.

\paragraph{Temporal LiDAR segmentation}
SemanticKITTI~\cite{semantickitti} defines a single-scan task with 19 classes and a multi-scan task with 25 classes that additionally distinguishes moving from static objects.
Multi-scan methods aggregate a fixed number of past scans or their features~\cite{svqnet,taseg,mars3d,fourdcs}, so their cost increases with the number of aggregated scans.
Recurrent approaches maintain a state instead.
Duerr~\etal~\cite{duerr2020} propagate a recurrent memory in the range view and align it with the ego motion.
MemorySeg~\cite{memoryseg} keeps a sparse latent memory in world coordinates, refines it with a sparse convolutional GRU and decodes the current scan from point features and the memory; it reports an improvement from 67.2 to 70.8 mIoU on SemanticKITTI validation with its own backbone and a retrained decoder.
4DSegStreamer~\cite{segstreamer} addresses latency in streaming 4D panoptic segmentation with a dual-thread design.
In contrast, we focus on the single-scan label space in a streaming setting and keep both the backbone and the classifier frozen.

\paragraph{Memory for 3D perception}
Memory-based adapters~\cite{memadapter} equip offline indoor RGB-D models with online perception by inserting memory modules and fine-tuning the network.
In camera-based 3D perception, streaming memories are widely used, \eg object queries propagated across frames for detection~\cite{streampetr} and scene-level spatiotemporal memories for occupancy prediction~\cite{stocc}.
Classical occupancy mapping updates free and occupied space by ray casting~\cite{octomap}, and visibility has also been exploited for 3D detection~\cite{wysiwyg}.
We examine whether such free-space reasoning benefits a learned memory.

\paragraph{State-space models and streaming attention}
Selective state-space models make the step size of a linear recurrence depend on the input~\cite{mamba} and are closely related to a class of masked attention~\cite{mamba2}.
Griffin combines gated linear recurrences with local attention~\cite{griffin}, Clockwork RNNs update their modules at different rates~\cite{clockwork}, and stick-breaking attention replaces the softmax with a stick-breaking process~\cite{stickbreaking}.
For language models, StreamingLLM~\cite{streamingllm} and H$_2$O~\cite{h2o} study which tokens a streaming key--value cache should retain.
\ours brings these ideas to a spatial memory: each world cell evolves by its own selective recurrence, reading is local attention over a sparse key--value cache, and resolutions are combined by stick-breaking.

\section{Method}
\label{sec:method}

\begin{figure*}[t]
\centering
\graphicspath{{fig/}}
\includegraphics[width=\textwidth]{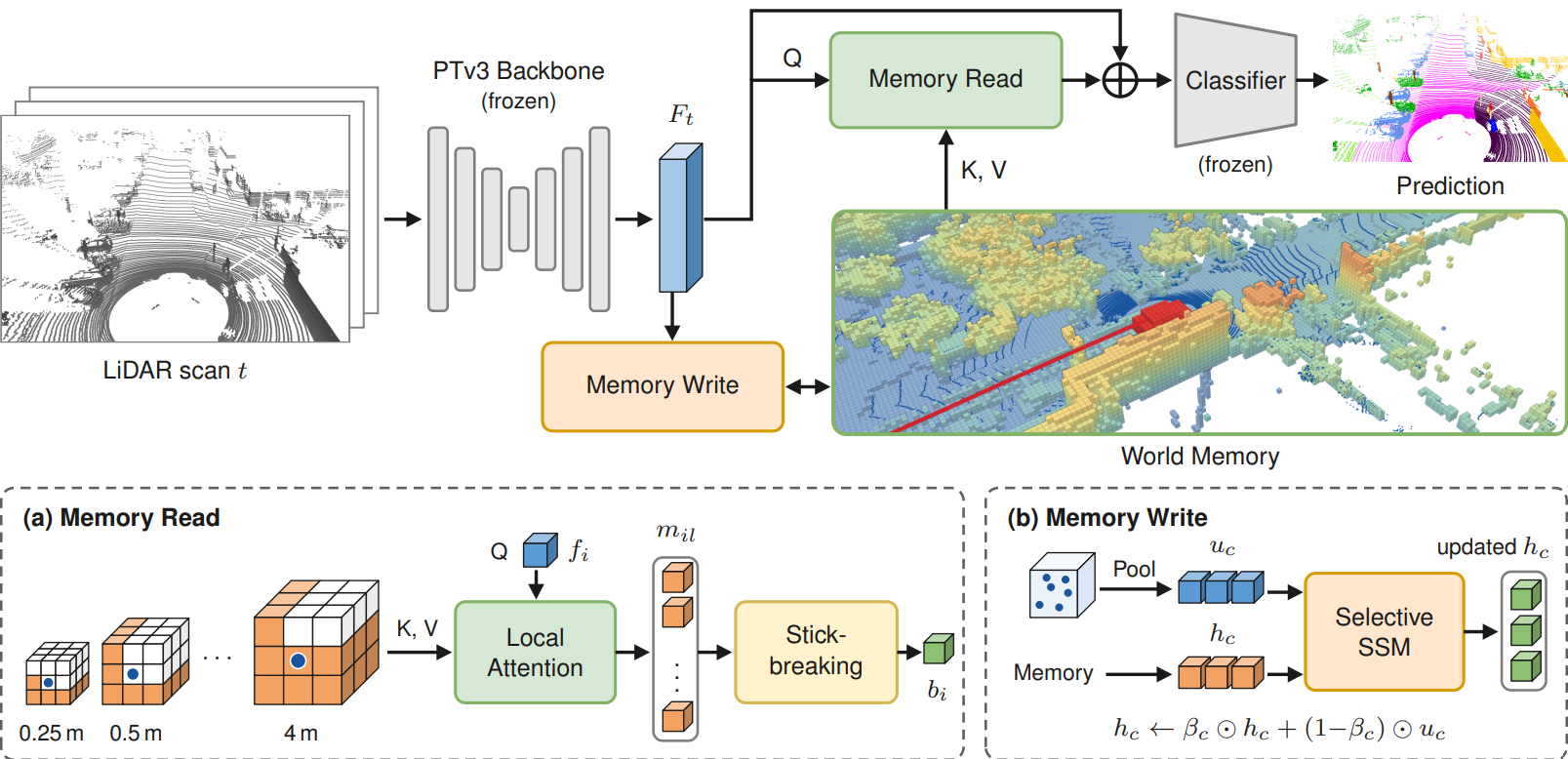}
\caption{\textbf{Overview of \ours.}
Top: the PTv3 backbone and the classifier are frozen, and only the memory modules are trained (0.21\,M parameters). The point features $F_t = \{f_i\}$ of scan $t$ query the world memory, which stores the cells of past scans in world coordinates. The retrieved features are added to $F_t$ through a zero-initialized projection, and the scan is written into the memory after the read.
(a)~Each point attends to the stored cells (orange) in its $3{\times}3{\times}3$ neighborhood at five cell sizes (0.25--4\,m), and stick-breaking combines the five results $m_{il}$ from fine to coarse into $b_i$.
(b)~The points in a cell $c$ are pooled into $u_c$, which updates the stored state $h_c$ with a selective decay $\beta_c$.
The scan, the prediction and the memory are real (same scan as \cref{fig:teaser}). The memory shows its 0.5\,m cells colored by height, with the car and its path in red and the points of the current scan in blue.}
\label{fig:overview}
\end{figure*}

\subsection{Problem Formulation}
At time step $t$, a LiDAR sensor provides a point cloud with coordinates $x_i \in \mathbb{R}^3$ and intensities, together with the sensor pose $T_t$, which maps the sensor frame to a world frame.
In streaming semantic segmentation, the label of every point of scan $t$ must be predicted using only scans $1, \dots, t$.
We are given a pretrained single-scan network composed of a backbone, which produces per-point features $f_i \in \mathbb{R}^{64}$, and a classifier, which maps these features to scores over $C = 19$ classes.
Both are kept frozen.
Our goal is to learn a memory module that improves the predictions with information from past scans, while leaving the network unchanged when no past information is available.
On SemanticKITTI, a scan contains about $1.2{\times}10^5$ points, or $9.4{\times}10^4$ after 5\,cm voxelization.

\subsection{Overview}
\ours is inserted between the frozen backbone and the frozen classifier (\cref{fig:overview}).
For each incoming scan, it performs three steps:
(1)~\emph{read}: every point retrieves information from the memory of past scans;
(2)~\emph{fuse}: the retrieved feature is added to the backbone feature through a zero-initialized residual and passed to the classifier;
(3)~\emph{write}: the current scan is written into the memory, and every observed cell updates its state.
Since reading precedes writing, the prediction for the current scan depends only on past observations, and an empty memory leaves the backbone unchanged.

\subsection{World-Anchored Memory}
The memory consists of five nested levels of sparse cells in world coordinates, with edge lengths $s_l = 0.25 \cdot 2^l$\,m for $l = 0, \dots, 4$ (0.25 to 4\,m).
A point at world position $X_i = T_t x_i$ falls into cell $\lfloor X_i / s_l \rfloor$ of level $l$.
We pack the integer cell index into a 64-bit key, so that the same location maps to the same entry in every frame, without re-voxelizing the memory or matching entries across frames.
Each entry stores a state $h_c \in \mathbb{R}^{128}$, the time $\tau_c$ of its last update and an evidence count $e_c$, which is a decayed count of the points written into it.
Entries farther than 80\,m from the vehicle are discarded, at most $8{\times}10^5$ entries are kept per level, and entries that are not observed in the current scan remain unchanged.
The world frame is defined by the sensor frame of the first scan.

\subsection{Reading the Past}
For point $i$ and level $l$, the candidates are the existing cells in the $3{\times}3{\times}3$ neighborhood of the point's cell.
Each candidate $c$ receives the score
\begin{equation}
\ell_{ilc} = \frac{q_{il}^{\top} k_{c}}{\sqrt{d_k}} + B_l(\Delta_{ic}, g_i) + \gamma_l \log(1 + e_c) - \rho\,\lambda_l\,a_c,
\label{eq:score}
\end{equation}
where $q_{il} = W^{l}_{q}\,\mathrm{LN}(f_i)$, $k_c = W^{l}_{k}\,\mathrm{LN}(h_c)$ and $d_k = 32$.
The term $B_l$ is a relative position bias expressed in the vehicle frame; it is bilinear in nine features of the neighbor offset $\Delta_{ic}$ and nine features $g_i$ of the point (speed, range, height, bearing and position within the cell), and it is initialized to zero.
The evidence term favors well-observed cells, while the last term penalizes stale cells according to their age $a_c = t - \tau_c$, scaled by the rate $\lambda_l$ of the level (\cref{sec:update}) and by a learned scalar $\rho$. Within a level, the candidates compete through a softmax, and the log-sum-exp of their scores drives a gate for the level:
\begin{equation}
\begin{aligned}
m_{il} &= \sum_{c} \operatorname{softmax}_{c}(\ell_{ilc})\, W^{l}_{v} h_c, \\
\zeta_{il} &= \sigma\big(\operatorname{LSE}_{c}\, \ell_{ilc} - \theta_l\big).
\end{aligned}
\end{equation}
The levels are then combined by stick-breaking from fine to coarse,
\begin{equation}
\pi_{il} = \zeta_{il} \prod_{l' < l} \big(1 - \zeta_{il'}\big), \qquad
b_i = \sum_{l} \pi_{il}\, m_{il}.
\end{equation}
The remaining weight $1 - \sum_l \pi_{il}$ is discarded, so a point that finds no relevant memory reads nothing.
Fine levels are thus consulted first, and coarser levels contribute only to the extent that the finer ones are not confident.

\paragraph{Fusion and identity}
The retrieved feature is added to the backbone feature through a residual connection,
\begin{equation}
f_i' = f_i + W_o b_i,
\end{equation}
where $W_o$ has no bias and is initialized to zero, and $f_i'$ is passed to the frozen classifier.
Training therefore starts exactly from the backbone.
Moreover, when the memory is empty, as for the first scan of a sequence or in single-scan use, the read is skipped and $f_i' = f_i$: the network reproduces the backbone bit for bit.

\subsection{Writing and Updating}
\label{sec:update}
After reading, the scan is written into all levels: every cell that contains at least one point of the current scan is updated or created.
The observation of cell $c$ is a weighted mean of the features of its points,
\begin{equation}
u_c = \frac{\sum_{i \in c} \omega_i\, W_u \mathrm{LN}(f_i)}{\sum_{i \in c} \omega_i},
\end{equation}
where $\omega_i$ is a learned positive weight computed from the point feature and from the height, horizontal offset and range of the point relative to the cell; it is initialized to 1.
A newly created cell starts from a prior: a fine cell from the updated state of its parent (levels are written from coarse to fine), and a new 4\,m cell from attention over 64 learned global slots, which are never read. Each cell then evolves according to a gated linear recurrence,
\begin{align}
h_c &\leftarrow \beta_c \odot h_c + (1 - \beta_c) \odot u_c, \label{eq:update}\\
\beta_c &= \exp(-\lambda_l\, \kappa_c\, \Delta t_c), \label{eq:decay}\\
\kappa_c &= \operatorname{softplus}\big(g(u_c,\ n_c,\ e_c,\ h_c,\ |u_c - h_c|)\big), \label{eq:gate}
\end{align}
where $\kappa_c \in \mathbb{R}^{128}$ is a per-channel rate predicted by a two-layer MLP $g$, $n_c$ is the point density of the cell in the current scan, and $\Delta t_c$ is the time elapsed since the last update of the cell, softened per level by a learned factor between one frame period and the full elapsed time.
Because the gate observes both the stored state and its discrepancy with the new observation, it can accelerate forgetting when the two disagree.
The evidence is updated as $e_c \leftarrow \bar\beta_c\, e_c + N_c$, where $\bar\beta_c$ is the mean of $\beta_c$ over channels and $N_c$ is the number of points in the cell.
The base rates follow $\lambda_l = \lambda_0\, 2^{-\alpha l}$ with learnable $\lambda_0$ and $\alpha$ ($\alpha = 0.714$ after training), and the first update of a new cell uses $\lambda_0$.
Unrolling the recurrence shows that the state of each cell is an exponentially weighted average of its own past observations with input-dependent step sizes, \ie, a selective state-space recurrence~\cite{mamba} that runs independently in every world cell at $O(1)$ cost per updated cell.

\subsection{Training}
Each training sample is a fragment of 6 warm-up scans followed by 4 consecutive supervised scans.
The warm-up scans, sampled with random strides of 1 to 3 frames, are only written into the memory, without gradients.
The supervised scans read, are supervised, and write; the computation graph of the memory is kept across them, so that what is written at one step is credited by the loss of later reads.
We use a class-weighted cross-entropy loss together with the Lov\'asz-softmax loss~\cite{lovasz}.
Only the memory module is trained (213{,}371 parameters), for 12 epochs of 3{,}600 fragments, with AdamW~\cite{adamw}, a learning rate of $2{\times}10^{-4}$ with a one-cycle schedule~\cite{onecycle}, batch size 1 and gradient accumulation over 2 steps.
Training takes about 17 hours on a single RTX 4090.

\subsection{Complexity}
\label{sec:cost}
The update touches only the cells observed in the current scan, and the memory is bounded by the area within 80\,m of the vehicle, so the cost per frame does not grow with the length of the sequence.
\Cref{tab:qk} compares the number of query--key pairs per frame with attention over a window of past points and with attention over the whole compressed memory.
For inference, we fuse reading, writing and updating into custom GPU kernels written in Triton~\cite{triton}; the fused implementation reproduces the reported accuracy.

\begin{table}[t]
\centering
\small
\setlength{\tabcolsep}{4pt}
\begin{tabular}{lcc}
\toprule
Read & Pairs per frame & Grows \\
\midrule
Attention, 40 past frames & $3.6{\times}10^{11}$ & yes \\
Attention, whole memory & $5.3{\times}10^{9}$ & no \\
\ours (upper bound) & $1.3{\times}10^{7}$ & no \\
\bottomrule
\end{tabular}
\caption{\textbf{Query--key pairs per frame} for $9.4{\times}10^4$ points per frame and $5.66{\times}10^4$ stored cells after 40 frames. ``Grows'' indicates whether the cost increases with the length of the history. \ours reads at most $5 \times 27$ cells per point.}
\label{tab:qk}
\end{table}

\section{Experiments}
\label{sec:experiments}

\subsection{Experimental Setup}
\label{sec:setup}

\paragraph{Dataset and backbone}
For the dataset, we evaluate on SemanticKITTI~\cite{semantickitti}, training on sequences 00--07 and \mbox{09--10} and evaluating on the 4{,}071 scans of sequence 08 with the 19 classes of the single-scan benchmark.
Since official PTv3 weights for SemanticKITTI are not available, we train PTv3~\cite{ptv3} with Pointcept~\cite{pointcept}, following the official recipe except for the batch size (2 on a single GPU instead of 12 on four GPUs).
The resulting backbone reaches 67.62 mIoU on single scans and 68.46 mIoU with four-rotation test-time augmentation, compared with 70.8 mIoU reported in~\cite{ptv3}.
The backbone and its classifier remain frozen in all experiments.

\paragraph{Streaming protocol}
Scans are processed in temporal order using the poses provided with the dataset.
Each scan is voxelized at 5\,cm with a fixed random seed per scan, so that all methods receive identical inputs.
Every raw point is assigned the prediction of its voxel, and a single confusion matrix is accumulated over the whole sequence, including the beginning of the stream.
Each scan is processed with a single forward pass, without test-time augmentation or voting.
For stability of long runs, the sequence is processed in chunks of 300 scans, each in a fresh process, and the memory is warmed up on the preceding 100 scans, which are not scored.
Chunked and single-pass evaluations agree within 0.02 mIoU, and repeated evaluations differ by less than 0.001 mIoU.
Each configuration is trained once.

\paragraph{Baselines}
We compare with
(i)~the frozen backbone, which is identical to \ours with its memory disabled;
(ii)~temporal smoothing, which warps the class probabilities of the previous scan with the pose and averages them with the current probabilities for points that share a 10\,cm voxel, $p = (1 - a)\,p_t + a\,p_{t-1}$, where we report the better of $a \in \{0.5, 0.7\}$; and
(iii)~an anchor memory, our earlier plug-in design, which assigns point features to at most 8{,}192 sparse anchors in world coordinates, updates the anchor states with a gated recurrence and reads them back to the points.
The input projection and classifier of the anchor memory were fine-tuned, so it scores 67.53 mIoU with its memory disabled.
We also report MemorySeg~\cite{memoryseg} for reference; since it uses a different backbone and retrains its decoder, the absolute numbers are not directly comparable.

\subsection{Main Results}

\begin{table}[t]
\centering
\small
\setlength{\tabcolsep}{5pt}
\begin{tabular}{lcc}
\toprule
Method & mIoU & $\Delta$ \\
\midrule
Frozen PTv3 (memory off) & 67.35 & -- \\
\quad + temporal smoothing & 67.86 & +0.51 \\
\quad + anchor memory (earlier) & 69.04 & +1.69 \\
\quad + \textbf{\ours} & \textbf{70.83} & \textbf{+3.48} \\
\midrule
\multicolumn{3}{l}{\emph{Other backbone, retrained decoder, as reported:}} \\
MemorySeg~\cite{memoryseg} & 67.2$\,\rightarrow\,$70.8 & +3.6 \\
\bottomrule
\end{tabular}
\caption{\textbf{Streaming semantic segmentation on SemanticKITTI validation} (sequence 08). Every raw point is scored after a single forward pass without test-time augmentation; one seed. $\Delta$: improvement over the frozen backbone.}
\label{tab:main}
\end{table}

\Cref{tab:main} summarizes the results.
\ours improves the frozen backbone from 67.35 to 70.83 mIoU.
Because the network with an empty memory is the backbone itself, this gain of 3.48 mIoU can be attributed entirely to the memory.
It is about twice the gain of our earlier anchor memory and nearly seven times that of temporal smoothing, so the memory does considerably more than smooth the predictions over time.
For comparison, four-rotation test-time augmentation improves the same backbone by only 0.84 mIoU on single scans, at four times the computation.
MemorySeg reports a comparable gain, but it uses a different backbone and retrains its decoder, whereas \ours leaves both the backbone and the classifier unchanged.

\subsection{Analysis by Distance and Class}

\begin{table}[t]
\centering
\small
\begin{tabular}{lcccc}
\toprule
Distance & Off & On & $\Delta$ & $\Delta_{\text{anchor}}$ \\
\midrule
0--10\,m & 69.38 & 72.13 & +2.75 & +0.89 \\
10--20\,m & 64.96 & 68.38 & +3.42 & +1.46 \\
20--30\,m & 60.30 & 65.39 & +5.10 & +2.87 \\
30--40\,m & 49.56 & 57.84 & +8.29 & +5.33 \\
\dist{40} & 38.51 & 50.99 & +12.47 & +6.43 \\
\midrule
All & 67.35 & 70.83 & +3.48 & +1.51 \\
\bottomrule
\end{tabular}
\caption{\textbf{Accuracy by distance from the vehicle.} mIoU of \ours with the memory disabled (off) and enabled (on). $\Delta_{\text{anchor}}$: the corresponding on--off difference of the anchor memory.}
\label{tab:distance}
\end{table}

The benefit of the memory depends strongly on the distance from the vehicle (\cref{tab:distance}).
The gain grows monotonically from +2.75 mIoU within 10\,m to +12.47 mIoU beyond 40\,m, where the backbone alone reaches only 38.51 mIoU, and it exceeds the gain of the anchor memory in every range.
Beyond 40\,m, the gain is much larger behind the vehicle (+21.40) than in front of it (+4.67).
Regions behind the vehicle were observed from a shorter distance a few frames earlier, so the memory can carry denser observations forward, whereas regions ahead have so far been seen only from farther away.
Because most evaluated points lie close to the vehicle (83\% of the scored voxels are within 20\,m), the overall mIoU understates the benefit of the memory in the far field.

\begin{table*}[t]
\centering
\scriptsize
\setlength{\tabcolsep}{2.1pt}
\begin{tabular}{lcccccccccccccccccccc}
\toprule
Method & mIoU & \rotatebox{90}{car} & \rotatebox{90}{bicycle} & \rotatebox{90}{motorcycle} & \rotatebox{90}{truck} & \rotatebox{90}{other-vehicle} & \rotatebox{90}{person} & \rotatebox{90}{bicyclist} & \rotatebox{90}{motorcyclist} & \rotatebox{90}{road} & \rotatebox{90}{parking} & \rotatebox{90}{sidewalk} & \rotatebox{90}{other-ground} & \rotatebox{90}{building} & \rotatebox{90}{fence} & \rotatebox{90}{vegetation} & \rotatebox{90}{trunk} & \rotatebox{90}{terrain} & \rotatebox{90}{pole} & \rotatebox{90}{traffic-sign} \\
\midrule
Frozen PTv3 & 67.35 & 96.4 & 56.1 & 76.3 & 88.2 & 58.4 & 75.5 & 90.0 & 0.1 & 95.4 & 60.3 & 83.9 & 0.8 & 90.3 & 61.2 & 88.0 & 69.3 & 74.2 & 64.9 & 50.1 \\
\ours & \textbf{70.83} & 97.6 & 59.8 & 76.6 & 93.8 & 76.1 & 80.3 & 92.5 & 0.0 & 95.9 & 67.7 & 85.1 & 1.1 & 91.7 & 64.9 & 88.8 & 75.1 & 75.3 & 67.9 & 55.6 \\
\midrule
$\Delta$ & +3.48 & +1.1 & +3.7 & +0.2 & +5.6 & +17.7 & +4.8 & +2.4 & $-$0.1 & +0.5 & +7.4 & +1.2 & +0.3 & +1.4 & +3.7 & +0.8 & +5.8 & +1.1 & +3.0 & +5.5 \\
\bottomrule
\end{tabular}
\caption{\textbf{Per-class IoU} on SemanticKITTI validation (sequence 08) under the streaming protocol, without test-time augmentation.}
\label{tab:perclass}
\end{table*}

The per-class results in \cref{tab:perclass} follow the same pattern.
\ours improves 18 of the 19 classes, and the largest gains occur for classes that are sparse or ambiguous in a single scan, namely other-vehicle (+17.7), parking (+7.4), trunk (+5.8), truck (+5.6), traffic-sign (+5.5) and person (+4.8).
Large, densely sampled classes such as road, building and vegetation, which the backbone already labels well (88.0 to 95.4 IoU), change by less than 1.5 IoU.
The only class that does not improve, motorcyclist, has almost no points in sequence 08 (0.06 $\rightarrow$ 0.00 IoU).

\subsection{Ablation Studies}
\label{sec:study}

\begin{figure*}[t]
\centering
\includegraphics[width=\textwidth,trim=0 0 0 17.5pt,clip]{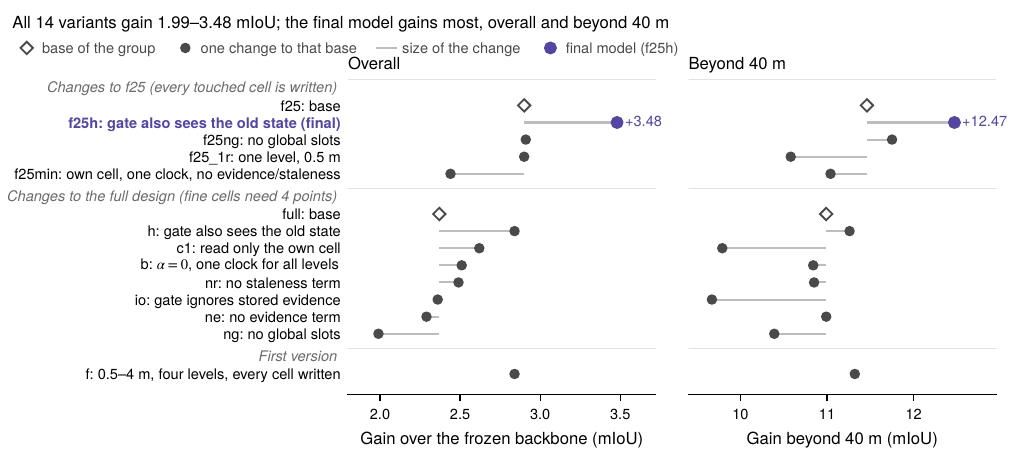}
\caption{\textbf{Design variants.} Improvement of each variant over the frozen backbone, overall (left) and beyond 40\,m (right); one seed each. Variants are grouped by the design that they modify, and a gray line connects each variant to the base of its group. All 14 variants improve the backbone by 1.99 to 3.48 mIoU; the final model, whose update gate also observes the stored state, improves it the most. \Cref{tab:variants} lists the numbers.}
\label{fig:variants}
\end{figure*}

Our initial design was guided by two hypotheses.
The first concerns resolution.
Since a location is observed from different distances over time, the resolution at which it can be remembered should depend on how much evidence the current observation provides, and our first full design therefore wrote a cell finer than 4\,m only if it contained at least four points of the current scan.
The second concerns forgetting.
Fine-scale content such as boundaries and small objects changes faster than coarse-scale content, so the forgetting rate should decrease with the cell size; a boundary moving at speed $v$ crosses a cell of size $s$ in time $s/v$, which suggests $\lambda_l \propto 2^{-\alpha l}$ with $\alpha \approx 1$.
To test these and other design choices, we trained 14 variants (\cref{fig:variants}) and fixed the comparison, the threshold and the resulting design decision before each experiment (\cref{tab:registered}).

\begin{table}[t]
\centering
\scriptsize
\setlength{\tabcolsep}{3pt}
\begin{tabular}{L{0.56\columnwidth}L{0.36\columnwidth}}
\toprule
Hypothesis & Result \\
\midrule
Writing only fine cells that hold $\geq$4 points is better than writing every observed cell & No: writing every cell is 0.53 better and is adopted \\
A single forgetting rate for all levels ($\alpha = 0$) is worse & No: +0.14 with $\alpha = 0$ \\
$\geq$5\% of the read weight falls on cells that the laser has since passed through & No: 1.9\% \\
The rate at which stored cells are contradicted halves with each coarser level & No: $\log_2$ slope of $-$0.40 \\
Five levels outperform a single 0.5\,m level & No: $-$0.01 overall, +0.88 beyond 40\,m \\
The global slots improve accuracy by $\geq$0.3 & No: $-$0.01 \\
The simplest read is within 0.3 of the full read & No: $-$0.45; the full read is kept \\
A state-aware gate improves accuracy by $\geq$0.3 & \textbf{Yes: +0.58; adopted} \\
\bottomrule
\end{tabular}
\caption{\textbf{Pre-specified tests.} The comparison and the threshold of each test were fixed before the experiment; one seed each. The last four rows compare variants of f25, the model before the state-aware gate (\cref{tab:variants}); the third and fourth rows are training-free diagnostics on f25. \Cref{tab:registered_full} lists all tests.}
\label{tab:registered}
\end{table}

All 14 variants improve the backbone, by 1.99 to 3.48 mIoU overall and by 9.67 to 12.47 mIoU beyond 40\,m, so the benefit of the memory does not hinge on a particular design.
Neither of the two hypotheses, however, is supported.
Writing every observed cell outperforms the evidence-dependent rule by 0.53 mIoU, and a single forgetting rate shared by all levels ($\alpha = 0$) is no worse than scale-dependent rates (+0.14 mIoU).
Two training-free diagnostics, which we designed to test refined versions of the hypotheses before implementing them, point in the same direction.
Only 1.9\% of the read weight falls on cells that the laser has since passed through, below the 5\% that we required before adding free-space evidence, and the rate at which stored cells are contradicted by new observations does not halve with each coarser level ($\log_2$ slope of $-0.40$, outside the pre-specified range $[-1.5, -0.5]$).
The learned value $\alpha = 0.714$ should therefore be regarded as a free parameter rather than as evidence for scale-dependent forgetting.

The remaining structural components contribute less than expected as well.
On f25, the reference model before the final change, a single 0.5\,m level performs on par with five levels (70.26 \vs 70.25 mIoU), although its gain beyond 40\,m is 0.88 mIoU lower.
Removing the global slots that initialize new coarse cells makes no difference on f25 ($-0.01$ mIoU), even though it costs 0.38 mIoU in the first full design.
The four details of the read, namely neighboring cells, per-level rates, the evidence term and the staleness term, have no measurable effect individually, yet removing all of them reduces accuracy by 0.45 mIoU, which suggests that they partially substitute for each other.
In contrast, letting the update gate observe the stored state and its discrepancy with the new observation (\cref{eq:gate}) is the only change with a clear individual contribution.
It improves the first full design by 0.48 mIoU and f25 by 0.58 mIoU, and it yields our final model.
A likely reason is that a gate that sees only the new observation can decide how strongly to write, but not whether the observation agrees with what the cell already stores.
Following our pre-specified plan, components without a measurable contribution were to be removed.
Since the multi-resolution structure and the global slots were tested on f25 rather than on the final model, we keep them in the final model but do not claim them as contributions.
Several differences lie close to their thresholds (\eg $-0.45$ and $+0.58$) and should be confirmed with multiple seeds.

\subsection{What Does the Memory Capture?}
\label{sec:diagnostics}

To understand how the memory is used, we analyze f25, the reference model before the state-aware gate, and compute its outputs with the memory enabled and disabled in the same pass; this analysis requires no training and reproduces the reported scores of f25 (70.25 and 67.35 mIoU).
We first ask where the memory is read.
To this end, we project every stored cell into the range image of the current scan and classify it as observed (a current point falls inside the cell), occluded (a return lies in front of it), seen through (the laser passed through it and returned from behind) or undetermined.
Of the total read weight, 71.9\% falls on cells observed in the current scan, 9.8\% on occluded cells, 1.9\% on cells seen through, 2.5\% on undetermined cells and 13.9\% on cells outside the field of view.
The memory therefore mainly accumulates evidence at locations that the current scan also observes, rather than completing unobserved regions.
The occluded share is high at the finest level (85.7\%), but this mostly reflects ground hidden by nearer ground at grazing angles and should not be interpreted as occlusion completion.
In the final model, the read weight is spread over all five levels, with shares of 0.28, 0.18, 0.21, 0.23 and 0.11 from 0.25 to 4\,m.

Accumulating evidence over time could blur moving objects, but we find no sign of this.
On the 1.66\,M points labeled as moving in 2{,}883 scans, accuracy rises from 0.957 to 0.966, including persons (0.901 to 0.924) and bicyclists (0.934 to 0.960), while static points improve from 0.924 to 0.933.
A different side effect appears around small objects.
Although the memory recovers points of small objects, it can also propagate their labels to the surrounding points.
With f25, it recovered 19\,k motorcycle points but introduced 45\,k false motorcycle predictions, 26\,k of which lie on the surrounding ground; almost all of them are static points, so they are not motion artifacts.
This spill does not originate from the coarse levels, since a single 0.5\,m level produces a comparable amount (median ratio of 0.98 over five small classes, against a threshold of 0.7).
It is reduced, however, by the state-aware gate, which brings it to 0.67 times that of f25 (median over the five classes) and raises the motorcycle IoU from 72.81 to 76.58, slightly above the backbone (76.35).
This is consistent with the explanation in \cref{sec:study} that comparing a new observation with the stored state helps each cell decide what to keep, although this observation is exploratory because it rests on a single seed and was not pre-specified.

\subsection{Qualitative Results}
\label{sec:qualitative}

\begin{figure*}[t]
\centering
\includegraphics[width=\textwidth]{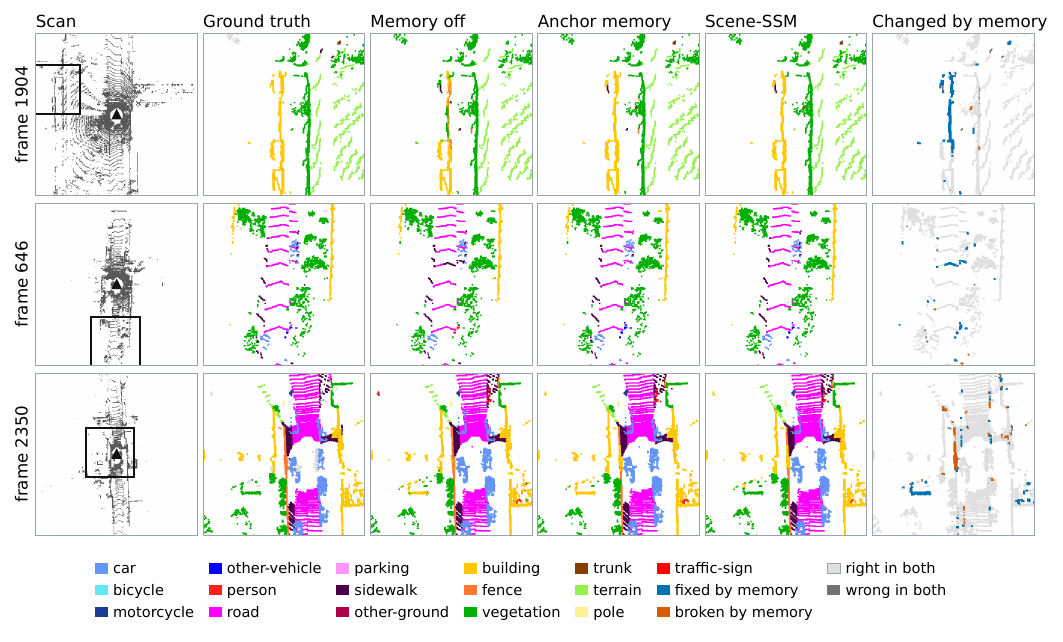}
\caption{\textbf{Qualitative comparison} on three frames of SemanticKITTI sequence 08, selected by rules fixed before the predictions were exported: the most net corrections beyond 40\,m (frame 1904), the net change closest to that of the median frame (frame 646), and the most net errors (frame 2350). First column: the whole scan within 50\,m, with the car (triangle) driving upward and the zoomed $30 \times 30$\,m window. Other columns: the zoomed window, seen from above. Last column: points that the memory corrects (blue) or makes wrong (orange), compared with the frozen backbone.}
\label{fig:qual}
\end{figure*}

\begin{figure*}[t]
\centering
\includegraphics[width=\textwidth]{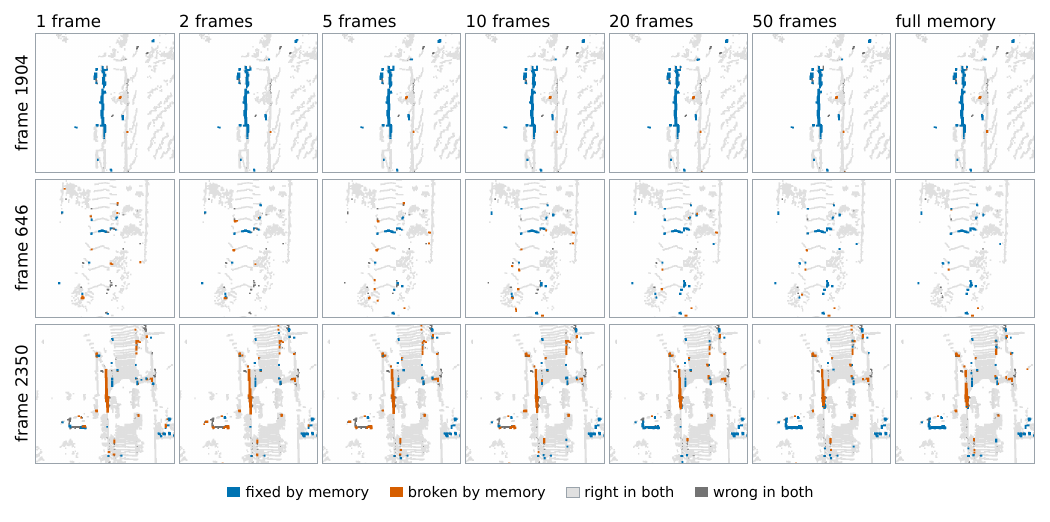}
\caption{\textbf{Effect of the length of the history.} For the frames and windows of \cref{fig:qual}, the memory is restarted $K$ frames before the current frame, so that it holds only the $K$ previous scans; full memory denotes the regular stream, which holds 146 to 350 previous scans in these examples. Each panel shows the points that the memory corrects (blue) or makes wrong (orange), compared with the frozen backbone.}
\label{fig:cut}
\end{figure*}

\Cref{fig:qual} compares predictions with the memory disabled and enabled on three frames.
To avoid choosing favorable examples, we fixed the selection rules before exporting the predictions: the frame with the most net corrections beyond 40\,m, the frame whose net change is closest to the median over all frames, and the frame with the most net errors.
For context, the memory corrects more points than it breaks in 3{,}395 of the 4{,}071 frames, and the median frame gains 548 correctly labeled points.
To show how much history each change requires, \cref{fig:cut} restarts the memory $K$ frames before each of these frames.

Frame 1904 illustrates the gains in the far field.
The frozen backbone labels a distant building partly as fence and vegetation, and the memory restores it, correcting 929 points beyond 40\,m while breaking 24.
The anchor memory corrects most of the same points (878 of 929), but its accuracy beyond 40\,m remains lower (91.8\% \vs 92.8\%).
Most of this correction is already available after a single previous scan, with a net gain of 781 points beyond 40\,m compared with 905 for the full memory.
Since the building lies ahead of the car and to its left, the previous scan observed it from a slightly larger distance, which suggests that the gain comes from combining sparse observations of the same location rather than from a closer view, in line with the diagnostics in \cref{sec:diagnostics}.
The median frame 646 shows a more common situation.
Its changes are small and scattered.
The memory corrects 922 points, mostly terrain that the backbone labels as sidewalk or vegetation, and breaks 374.
Unlike in frame 1904, the net gain builds up gradually with the length of the history, from 161 points with one previous scan to 548 with the full memory.

Frame 2350 shows the largest failure that we observed.
A fence next to the car, which the backbone labels correctly, is relabeled as building; this error accounts for 11{,}833 of the 11{,}977 points that the memory breaks, and the anchor memory makes the same mistake.
The error is already present when the memory holds only the previous scan, while a longer history corrects other structures in the frame and reduces the net loss from 16.2\,k to 11.1\,k points.
The failure therefore originates in the most recent scans rather than in stale content.
Like the label spill around small objects, it shows that the memory can override a correct prediction of the backbone.
More generally, the memory does not improve 676 of the 4{,}071 frames (17\%), and deciding when to trust the memory remains an open problem.

\subsection{Efficiency}

\begin{table}[t]
\centering
\small
\begin{tabular}{lcc}
\toprule
 & Backbone & \ours \\
\midrule
Parameters & 46.16\,M & 46.37\,M (+0.46\%) \\
Trainable parameters & -- & 0.21\,M \\
GFLOPs per frame & 729.4 & 746.5 (+2.34\%) \\
Latency (ms) & 84.1 & 91.0 (+0.1\%) \\
Peak memory (GB) & 0.38 & 1.31 \\
\bottomrule
\end{tabular}
\caption{\textbf{Cost per frame} on one RTX 4090 with batch size 1, model only. Latency is measured over frames 1000--1059 of sequence 08 after 100 warm-up frames; for \ours, we report the median over five alternating rounds of its difference from the backbone within the same round. FLOPs are averaged over every tenth frame and were measured on the unfused implementation.}
\label{tab:cost}
\end{table}

\Cref{tab:cost} lists the cost of the memory.
It adds 0.21\,M parameters, 2.3\% of the FLOPs and 6.9\,ms per frame, so that \ours runs at about 11 frames per second, close to the 10\,Hz rate of the sensor.
Peak GPU memory increases from 0.38 to 1.31\,GB, and the size of the memory itself is bounded because cells farther than 80\,m from the vehicle are removed.

\section{Limitations and Future Work}
\label{sec:limitations}

Our evaluation is limited to one dataset and one backbone, and each configuration was trained with a single seed.
Our PTv3 reproduction is below the published single-scan accuracy, and a memory may benefit a weaker backbone more; backbones with official weights and additional datasets such as nuScenes are needed to establish generality.
Differences close to the decision thresholds should be confirmed with multiple seeds.
We rely on the poses provided with the dataset and have not yet evaluated robustness to pose noise or online odometry.
Finally, we address the single-scan label space.
Distinguishing moving from static objects, as required by the multi-scan benchmark, would require an additional output, and a comparison with MemorySeg on the same backbone remains future work.

\section{Conclusion}
\label{sec:conclusion}

We presented \ours, a sparse world memory that turns a frozen single-scan LiDAR segmentation network into a streaming one.
By reading the past before writing the current scan and fusing the result through a zero-initialized residual, \ours leaves the backbone unchanged when no history is available, while each world cell evolves through its own gated linear recurrence.
On SemanticKITTI, it improves a frozen PTv3 by 3.48 mIoU overall and by 12.47 mIoU beyond 40\,m, with 0.21\,M trainable parameters and 6.9\,ms of additional latency per frame.
Our controlled study suggests that such a memory does not require an evidence-dependent resolution, scale-dependent forgetting or multiple resolutions.
What matters is the accumulation of evidence at the same locations over time, combined with an update gate that compares each new observation with the stored state. \\

\noindent\textbf{Acknowledgments}\\
This research work is partially supported by National Science and Technology Council, Taiwan, under grant number: 114-2221-E-032-011-.

\appendix
\section{Additional Details}
\label{sec:appendix}

\begin{table*}[t]
\centering
\scriptsize
\setlength{\tabcolsep}{4pt}
\begin{tabular}{lL{0.42\textwidth}L{0.13\textwidth}L{0.30\textwidth}}
\toprule
ID & Hypothesis and threshold & Comparison & Outcome \\
\midrule
H1 & Resolution follows the evidence: writing a cell finer than 4\,m only when it holds $\geq$4 points is better than writing every observed cell & full \vs f25 & Not supported: f25 is 0.53 better; the rule is dropped \\
H3 & Forgetting depends on scale: a single forgetting rate for all levels ($\alpha = 0$) is worse & b \vs full & Not supported: b is 0.14 better \\
H5 & Deformable sampling outperforms the fixed neighborhood & -- & Not implemented: reading only the cell of the point was already 0.26 better (c1) \\
H6 & The evidence term of the read contributes on its own & ne \vs full & Not supported: $-$0.07 \\
H7 & A gate that also observes the stored state makes no difference & h \vs full & Not supported: +0.48; retested on f25 as G2 \\
R1 & Five levels outperform a single 0.5\,m level by $\geq$+0.5 overall or $\geq$+2.0 beyond 40\,m & f25 \vs f25\_1r & Not supported: $-$0.01 overall, +0.88 beyond 40\,m \\
G & Free-space evidence is worth adding: $\geq$5\% of the read weight falls on cells that the laser has since passed through & diagnostic on f25 & Not supported: 1.9\% (2.9\% when only the center pixel is tested); not implemented \\
S & Forgetting emerges from the evidence: the rate at which stored cells are contradicted halves with each coarser level ($\log_2$ slope in $[-1.5, -0.5]$) & diagnostic on f25 & Not supported: rates of 0.0273, 0.0342, 0.0366, 0.0242 and 0.0080 (0.25 to 4\,m); slope $-$0.40 \\
TTA & Our backbone is within 0.5 of the PTv3 paper with four-rotation test-time augmentation & backbone + TTA & Not supported: 68.46, 2.34 below \\
S1 & The simplest read (own cell, single rate, no evidence or staleness term) is at most 0.3 below f25 & f25min \vs f25 & Not supported: $-$0.45 (69.80); f25 is kept \\
P1 & The global slots help: f25 is at least 0.3 above f25 without global slots & f25 \vs f25ng & Not supported: $-$0.01 (70.26 without slots) \\
G2 & A gate that also observes the stored state adds $\geq$+0.3 on f25 & f25h \vs f25 & \textbf{Supported: +0.58 (70.83); adopted as the final model} \\
SP & Label spill around small objects comes mainly from the coarse levels: the extra false positives of a single 0.5\,m level are below 0.7 times those of f25 (median over bicycle, motorcycle, truck, pole and trunk) & f25\_1r \vs f25, diagnostic & Not supported: median of 0.98 (0.98, 0.70, 0.83, 1.00 and 1.22) \\
I1 & With the memory disabled, the streaming output equals that of the backbone bit for bit across processes & memory off \vs backbone & Not met as specified: 67.3535 \vs 67.3544 (see text) \\
I2 & The single-scan accuracy of the memory model equals that of the backbone, 67.62 $\pm$ 0.01 & single-scan test & Not met as specified: 67.68 (see text) \\
\bottomrule
\end{tabular}
\caption{\textbf{All pre-specified tests.} The variants are defined in \cref{tab:variants}; ``full'' denotes the first full design.}
\label{tab:registered_full}
\end{table*}

\begin{table*}[t]
\centering
\small
\begin{tabular}{llccccc}
\toprule
Variant & Change & mIoU & $\Delta$ & $\Delta_{0\text{--}10\,\mathrm{m}}$ & $\Delta_{\geq 40\,\mathrm{m}}$ & $\alpha$ \\
\midrule
full & first full design: fine cells need 4 points to be written & 69.72 & +2.37 & +1.62 & +10.99 & 0.928 \\
b & full, $\alpha=0$ (single forgetting rate) & 69.86 & +2.51 & +1.79 & +10.84 & 0.000 \\
c1 & full, read only the cell of the point & 69.98 & +2.62 & +2.15 & +9.79 & 0.749 \\
ne & full, no evidence term & 69.65 & +2.29 & +1.54 & +10.99 & 0.929 \\
io & full, gate ignores the stored evidence & 69.71 & +2.36 & +1.83 & +9.67 & 0.913 \\
h & full, gate also observes the stored state & 70.20 & +2.84 & +2.12 & +11.26 & 0.902 \\
nr & full, no staleness term & 69.84 & +2.49 & +1.81 & +10.85 & 0.781 \\
ng & full, no global slots & 69.34 & +1.99 & +1.23 & +10.39 & 0.993 \\
f & first version: 0.5--4\,m, four levels, every cell written & 70.19 & +2.84 & +2.35 & +11.32 & 0.665 \\
\midrule
f25 & full without the 4-point rule & 70.25 & +2.90 & +2.32 & +11.46 & 0.725 \\
\textbf{f25h} & f25, gate also observes the stored state (final) & \textbf{70.83} & \textbf{+3.48} & \textbf{+2.75} & \textbf{+12.47} & 0.714 \\
f25\_1r & f25, a single 0.5\,m level & 70.26 & +2.90 & +2.44 & +10.58 & -- \\
f25ng & f25, no global slots & 70.26 & +2.91 & +2.29 & +11.75 & 0.710 \\
f25min & f25, own cell, single rate, no evidence or staleness term & 69.80 & +2.44 & +2.16 & +11.04 & 0.000 \\
\bottomrule
\end{tabular}
\caption{\textbf{Design variants} (streaming mIoU, one seed each). $\Delta$: memory on minus memory off; with the memory disabled, every variant is the frozen backbone (67.35). Each variant changes a single aspect of the design of its group, except f25min, which removes four read details at once. $\alpha$: the learned exponent of the level rates at the end of training ($\alpha$ has no effect with a single level).}
\label{tab:variants}
\end{table*}

\begin{figure*}[t]
\centering
\begin{minipage}[b]{0.47\textwidth}
\centering
\includegraphics[width=\linewidth,trim=0 0 0 28pt,clip]{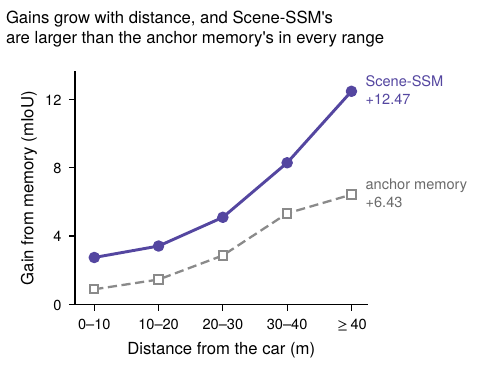}
\caption{\textbf{Improvement from the memory by distance from the vehicle}, for \ours and the anchor memory (memory on minus memory off). The numbers are given in \cref{tab:distance}.}
\label{fig:distance}
\end{minipage}\hfill
\begin{minipage}[b]{0.47\textwidth}
\centering
\includegraphics[width=\linewidth,trim=0 0 0 21pt,clip]{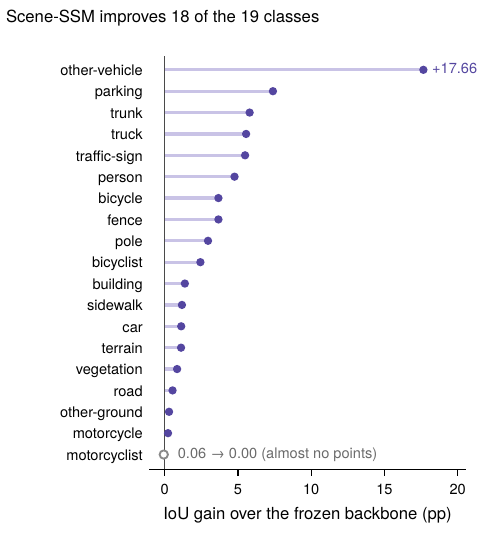}
\caption{\textbf{Per-class IoU improvement of \ours over the frozen backbone.} The numbers are given in \cref{tab:perclass}.}
\label{fig:perclass}
\end{minipage}
\end{figure*}

\subsection{All Pre-specified Tests}

\Cref{tab:registered_full} lists every test that we specified in advance, together with the comparison, the threshold and the outcome.
The thresholds were written into the configuration files before each run and were not changed afterwards; all numbers are streaming mIoU on SemanticKITTI validation with one seed.
Two planned tests were not carried out: whether $\alpha$ converges to the same value from three different initializations, which became moot once a single forgetting rate proved sufficient, and a two-seed repetition of H1, whose outcome no longer affects the final model.

\paragraph{Identity checks}
The identity checks I1 and I2, which we ran on earlier variants, were not met as specified, although only by small margins.
We traced the differences as follows.
Within a single process, the backbone and the memory model with an empty memory produce bit-identical outputs.
Across two processes, however, the backbone alone differs on 1{,}291 points (less than 0.001 mIoU), and its single-scan score changed from 67.62 to 67.65 between two runs.
The differences therefore stem from nondeterminism in the evaluation pipeline rather than from the model, and all conclusions in this paper rely on differences that are much larger than this noise.

\subsection{Design Variants}

\Cref{tab:variants} gives the numbers behind \cref{fig:variants}.
The first group modifies the first full design one aspect at a time; the second modifies f25, the full design without the 4-point rule, which served as the reference model until the state-aware gate was adopted.
\Cref{fig:distance,fig:perclass} visualize the improvements by distance and by class reported in \cref{tab:distance,tab:perclass}.

\subsection{Implementation Details}
The memory is stored per level as arrays sorted by the packed cell key, so that looking up a cell is a binary search.
Neighborhood reads are gathered per level; points that fall into the same cell share their candidates, and the key and value of each stored cell are computed once per frame.
For training, we implement the sparse point--cell products as custom autograd functions that process the pairs in blocks of $2^{19}$, so that no copy of size $[\text{pairs} \times d]$ is kept in memory.
For inference, we fuse reading, writing and updating into ten Triton kernels and reduce the number of host--device synchronizations per frame from three to two.
In the same latency measurement, the unfused implementation (with its diagnostics enabled) adds 74.1\,ms per frame and the fused one 6.9\,ms, and the fused path reproduces the reported 70.83 mIoU.

\end{document}